\documentclass[journal,twocolumn]{IEEEtran}
\usepackage{xcolor}
\usepackage[colorlinks,urlcolor=blue,linkcolor=blue,citecolor=blue]{hyperref}
\expandafter\def\expandafter\UrlBreaks\expandafter{\UrlBreaks\do\/\do\*\do\-\do\~\do\'\do\"\do\-}
\usepackage{amsmath,amssymb,graphicx}
\usepackage{booktabs}
\usepackage{tabularx}
\usepackage{array}

\usepackage[normalem]{ulem}

\begin{document}


\title{Artificial Non-Neuronal Networks ($AN^3$)}

\author{Samitha Somathilaka and Sasitharan Balasubramaniam%
\thanks{The authors are with the School of Computing, University of Nebraska-Lincoln, Lincoln, NE, USA.}}


\maketitle

\begin{abstract} Artificial intelligence has largely evolved around computational architectures inspired by neuronal information processing. However, biological intelligence also emerges in organisms without nervous systems, offering alternative principles for artificial computation. This paper introduces Artificial Non-Neuronal Networks ($AN^3$), a new AI architecture inspired by bacterial gene regulatory networks. $AN^3$ incorporates heterogeneous computing and regulatory nodes, dynamic modulation of computational interactions, temporal memory, and evolutionary learning. These mechanisms enable high computational expressivity with compact network architectures, context-aware information processing, and effective learning from limited training data. Initial experiments demonstrate the ability of $AN^3$ to approximate nonlinear functions and generalize to unseen inputs using compact networks with relatively few trainable parameters. Beyond these initial demonstrations, we outline open research opportunities for developing $AN^3$ into a broader family of AI architectures inspired by non-neuronal biological systems.
\end{abstract}

\IEEEPARstart{A}{rtificial} intelligence (AI) \cite{turing1950computing} has advanced rapidly through artificial neural networks (ANNs) \cite{hinton1992neural}, which now underpin applications ranging from autonomous systems to large-scale generative models. Much of this success originates from the extraordinarily productive idea of drawing inspiration from the nervous system and abstracting neuronal information processing into artificial computational architectures \cite{li2024brain}. This paradigm has led to increasingly powerful models and has inspired alternative approaches such as spiking neural networks \cite{yamazaki2022spiking} and neuromorphic computing \cite{kudithipudi2025neuromorphic}. Yet, as AI continues to evolve, an important question emerges: \textit{should neuronal systems define the boundaries of biological inspiration for artificial intelligence?}

Nature, however, offers a much broader perspective on intelligence. Numerous organisms exhibit sophisticated adaptive behaviors despite having no nervous system or brain. They sense environmental changes, respond to threats, compete for resources, cooperate with neighboring organisms, and adapt their behavior to changing conditions. These capabilities demonstrate that adaptive information processing is not exclusive to neuronal systems, but can emerge from diverse biological mechanisms shaped by evolution. Drawing inspiration from these mechanisms could lead to fundamentally different computational units, network structures, and learning processes, opening new directions for AI beyond conventional neuron-inspired architectures. Such architectures could be particularly relevant to problems involving changing environments, strategic adaptation, distributed decision-making, cooperation, and competition.

\begin{figure*}[!t]
\centerline{\includegraphics[width=0.9\textwidth]{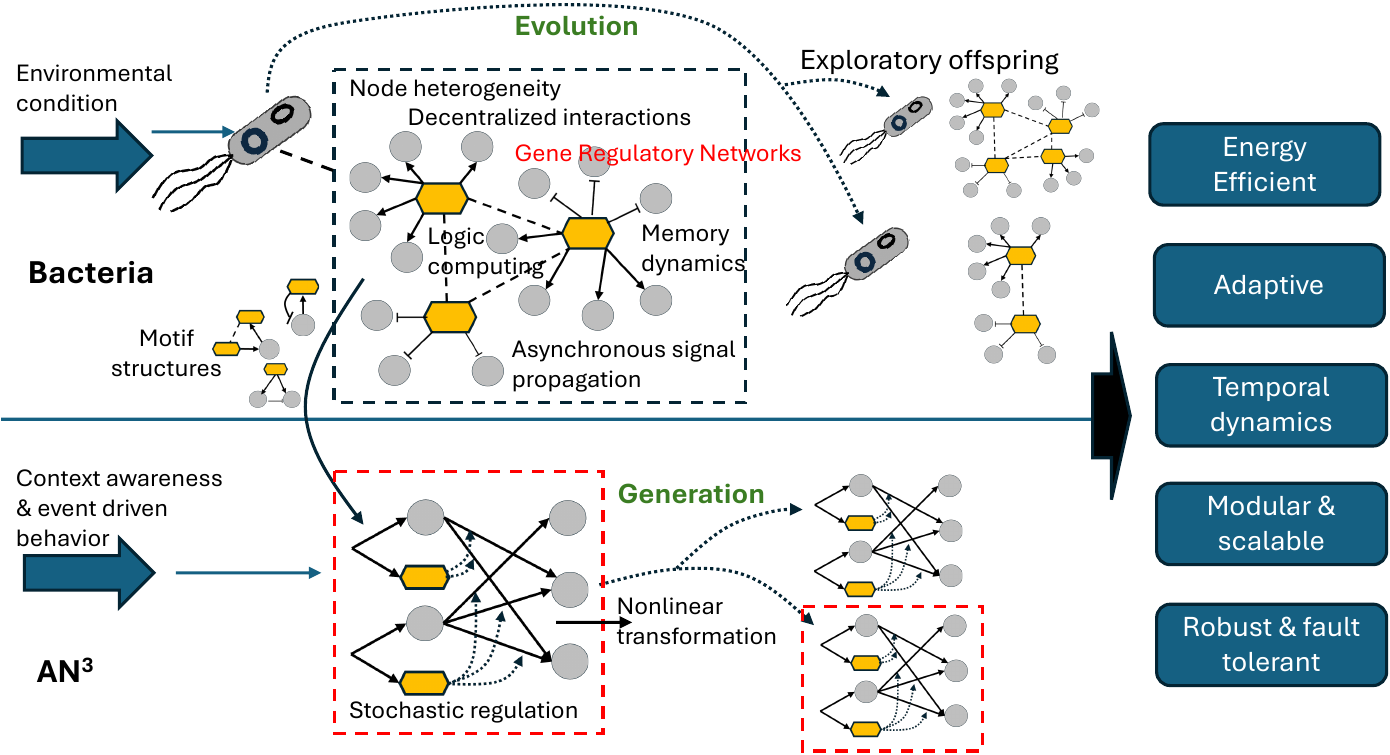}}
\caption{Conceptual overview of Artificial Non-Neuronal Networks (AN$^3$). Information-processing principles of bacterial GRNs, including heterogeneous regulatory interactions, temporal memory, network motifs, and adaptive behavior, are abstracted into artificial computational mechanisms. This biological-to-computational mapping provides the foundation for developing AN$^3$ architectures capable of context-dependent computation and adaptation.}
\label{fig:fig1}
\end{figure*}

Bacteria provide a compelling starting point for exploring alternative AI architectures. Despite being single-celled organisms without neurons, bacteria exhibit remarkably intelligent behaviors, strategically adapting to diverse and fluctuating environments. They can retain a short-term memory of past conditions to navigate chemical gradients \cite{krembel2015universal}, anticipate upcoming environmental changes by learning their temporal order \cite{mitchell2009adaptive}, and coordinate population-wide decisions through molecular communication \cite{bassler2002small}. Such capabilities have led researchers to argue that bacterial behavior exhibits hallmarks of cognition \cite{lyon2015cognitive}. Central to this adaptability are gene regulatory networks (GRNs), in which genes and regulatory elements interact through activation, repression, and feedback to coordinate cellular responses to environmental changes. These networks demonstrate how complex, seemingly intelligent behaviors can emerge from distributed molecular interactions, without any centralized nervous system. In our previous work \cite{somathilaka2023revealing, somathilaka2025analyzing}, we abstracted bacterial GRNs into Gene Regulatory Neural Networks (GRNNs) by quantifying gene–gene regulatory interactions using experimental transcriptomic data and representing genes as computational units termed gene-perceptrons. Through in silico analyses, we demonstrated that naturally occurring regulatory networks possess diverse computational capabilities, including nonlinear regression, classification, and parallel information processing.

ANNs are typically built from largely uniform computational units connected through scalar weights that remain fixed once training is complete. In contrast, GRNs employ heterogeneous regulatory components, whose interactions act less like fixed weights and more like functions that respond to the current regulatory and environmental state. The influence of one gene on another can strengthen, weaken, or even reverse depending on the concentrations of its regulators, enabling context-aware information processing without requiring learning or permanent modifications to the underlying regulatory network. These dynamic interactions are further shaped by feedback mechanisms and recurring network motifs. These differences raise the fundamental question of whether the computational principles underlying bacterial GRNs could inspire entirely new AI architectures rather than simply being modeled using existing neural networks.

This paper introduces \textbf{Artificial Non-Neuronal Network (AN$^3$}), a new class of bio-inspired AI architecture that draws inspiration from bacterial GRNs. Unlike conventional approaches that employ ANNs to model biological systems, AN$^3$ translates the regulatory mechanisms, interactions, and network structures of  bacterial GRNs into artificial computational architectures,  as conceptually illustrated in Fig.~\ref{fig:fig1}. This establishes an alternative approach to AI in which biological regulatory principles directly shape how artificial networks are constructed, learn, and process information. We present the biological foundations and computational architecture of AN$^3$, demonstrate its capabilities through nonlinear function approximation and learning experiments, and discuss future research opportunities.

\section{BACTERIA AS A MODEL FOR NON-NEURONAL INTELLIGENCE}

To establish the biological foundations of AN$^3$, we examine how bacterial GRNs support information processing through heterogeneous regulatory interactions, context-dependent regulation, molecular memory, and evolutionary adaptation.

\subsection{Gene Regulatory Networks as the Basis of Non-Neuronal Intelligence}

Bacteria inhabit environments that fluctuate in nutrient availability, temperature, acidity, chemical composition, and exposure to harmful substances \cite{shimizu2014regulation}. To survive, they must sense these changes, integrate multiple environmental signals, and coordinate appropriate cellular responses. For example, \textit{Escherichia coli} (\textit{E.coli}) can survive both outside a host and within the gastrointestinal tract, where environmental conditions and resource availability differ considerably \cite{vanelsas2011survival}. Such adaptability demonstrates that complex decision-making and coordinated behavior can emerge through distributed molecular interactions without a centralized nervous system.

In GRNs, the gene expression is controlled through interactions involving transcription factors and other regulatory components. These interactions not only activate or repress gene expression but also dynamically modulate its magnitude, enabling bacteria to integrate environmental signals and internal cellular states to coordinate complex cellular functions. A fundamental characteristic of GRNs is the heterogeneity of their components and interactions, where regulatory molecules not only participate in information processing but also modulate how information propagates through the network. From a computational perspective, GRNs therefore represent distributed information-processing systems capable of signal integration, nonlinear transformations, and conditional responses. The emergence of complex cellular behavior through these regulatory mechanisms provides a biological foundation for exploring AI beyond neuron-inspired computational architectures.

\begin{table*}[t]
\centering
\caption{Comparison of AI Architectures and their Computational Mechanisms}
\label{tab:architecture_comparison}
\footnotesize
\renewcommand{\arraystretch}{1.25}
\setlength{\tabcolsep}{4pt}

\begin{tabularx}{\textwidth}{
    >{\raggedright\arraybackslash}p{2.1cm}
    *{4}{>{\raggedright\arraybackslash}X}
}
\toprule
\textbf{Characteristic} &
\textbf{DNN} &
\textbf{SNN} &
\textbf{GNN/GAT} &
\textbf{AN$^3$} \\
\midrule

Biological inspiration &
Artificial neurons &
Spiking neurons &
Graph-structured relationships &
Bacterial GRNs \\

Network organization &
Typically layered &
Spiking neuron networks &
Graph-based message passing &
Computing and regulatory nodes \\

Information processing &
Weighted nonlinear transformations &
Spike-driven dynamics &
Neighborhood aggregation and attention &
Regulatory modulation of computation \\

Learning &
Primarily gradient-based &
Spike-based or gradient-based &
Primarily gradient-based &
Evolutionary optimization of network parameters \\

Temporal memory &
Architecture-dependent &
Neuronal and synaptic states &
Requires temporal extensions &
Node-state accumulation and decay \\

Adaptive interactions &
Learned weights; optional gating &
Synaptic plasticity and modulation &
Learned message weights or attention &
Regulatory nodes modulate connection influence \\


\bottomrule
\end{tabularx}

\vspace{2pt}
\parbox{\textwidth}{
\scriptsize
DNN: Deep Neural Network;
SNN: Spiking Neural Network;
GNN: Graph Neural Network;
GAT: Graph Attention Network;
GRN: Gene Regulatory Network.
Descriptions represent common implementations
rather than universal architectural limitations.
}
\end{table*}

\subsection{Context-Dependent Regulatory Plasticity}
Bacterial GRNs exhibit regulatory plasticity, whereby the functional influence of regulatory interactions is dynamically modulated by environmental conditions and intracellular states. Through molecular sensing mechanisms, bacteria detect changes in their surroundings and translate these signals into modifications in the activity of regulatory components. Consequently, the influence of a particular regulator on downstream gene expression is not necessarily fixed but depends on the prevailing biological context. Regulatory pathways that dominate cellular responses under one condition may become suppressed under another, while previously inactive pathways may become activated.

This context-dependent regulation enables bacteria to exhibit different functional behaviors without necessarily altering their underlying genetic network structure. From a computational perspective, context awareness provides information about prevailing conditions, while regulatory plasticity translates this information into functional adjustments, enabling adaptive behavior. This ability to dynamically modulate information-processing interactions, rather than merely altering their outputs, provides a fundamental biological inspiration for context-aware computing in AN$^3$.

\subsection{Molecular Memory and Temporal Dynamics}

Beyond responding to prevailing environmental conditions, bacteria can retain information about past stimuli through the temporal dynamics of intracellular molecular processes. In bacterial GRNs, the production, accumulation, and degradation of regulatory molecules, such as transcription factors and regulatory RNAs, introduce temporal persistence into regulatory interactions \cite{gao2017counterbalancing}. Consequently, the influence of an environmental stimulus can persist even after the stimulus has disappeared. Differences in molecular production and degradation rates enable regulatory components to retain historical information over different timescales, allowing cellular responses to depend on both current and previous environmental conditions.

From a computational perspective, these molecular dynamics constitute an intrinsic memory mechanism embedded within the information-processing machinery itself. These biological properties inspire distributed temporal memory in AN$^3$, enabling history-dependent computation.





\subsection{Evolutionary Adaptation and Learning}

Beyond context-dependent regulatory plasticity and molecular memory within individual cells, bacterial populations refine their adaptive capabilities across successive generations through evolutionary processes. Genetic mutations introduce variations in regulatory components, interaction strengths, and gene expression patterns, allowing populations to explore alternative regulatory configurations. Under environmental selection pressures, individuals with advantageous regulatory characteristics are more likely to survive and reproduce, enabling beneficial traits to propagate across generations. Through repeated cycles of variation, inheritance, and selection, bacterial populations can develop regulatory mechanisms better suited to their environmental conditions.

From a computational perspective, evolutionary adaptation represents a population-level mechanism for refining information-processing capabilities. While neuronal learning primarily involves experience-dependent modifications of neuronal and synaptic properties, bacterial evolution achieves functionally analogous outcomes through the selection and inheritance of advantageous regulatory characteristics. Although operating through fundamentally different biological mechanisms and timescales, evolutionary adaptation provides an alternative biological inspiration for artificial learning. AN$^3$ draws on this principle to develop a population-based learning mechanism in which computational and regulatory parameters are progressively refined through stochastic variation and performance-based selection.

\section{ARTIFICIAL NON-NEURONAL NETWORK PARADIGM}
Building on these principles, AN$^3$ translates the information-processing mechanisms of bacterial GRNs into an artificial computational architecture. Rather than reproducing biological processes directly, AN$^3$ abstracts their underlying properties, including heterogeneous regulatory interactions, temporal memory, and modular network organization. As summarized in Table~\ref{tab:architecture_comparison}, AN$^3$ differs from established AI architectures in its explicit separation of computation and regulation, where dedicated regulatory nodes modulate the interactions between computing nodes.

\subsection{AN$^3$ Computational Building Block}

\begin{figure}[!t]
    \centering
    \includegraphics[width=0.8\linewidth]{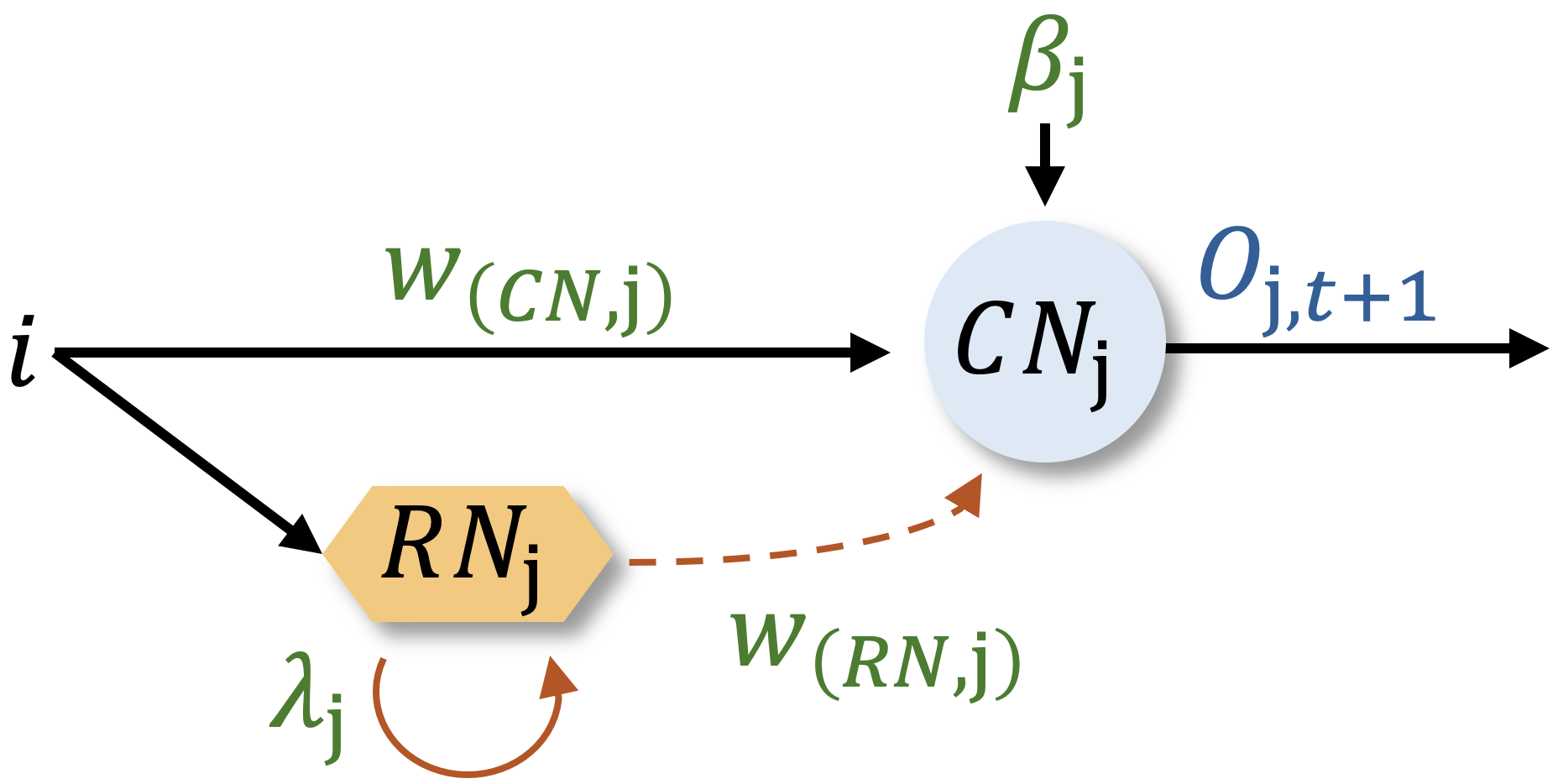}
    \caption{Fundamental computing and regulatory unit of AN$^3$. The input signal $i$ is simultaneously received by the computing node $CN_j$ and its associated regulatory node $RN_j$. The $RN_j$ dynamically modulates the effective computational weight based on the baseline computational weight $w_{(CN,j)}$ and the regulatory weight $w_{(RN,j)}$, while the recurrent regulatory memory, governed by the learnable parameter $\lambda_j$, retains historical input information. The $CN_j$ processes the input signal using the dynamically modulated computational weight and incorporates the learnable bias $\beta_j$ to generate the output $O_{j,t+1}$.}
    \label{fig:AN3_base_model}
\end{figure}

As illustrated in Figure~\ref{fig:AN3_base_model}, AN$^3$ translates the heterogeneous regulatory interactions of bacterial GRNs into two types of artificial nodes: Computing Nodes (CNs) and Regulatory Nodes (RNs). Inspired by the context-dependent modulation of gene expression in bacterial GRNs, CNs process incoming information, while RNs dynamically regulate the strength and sign of computational interactions between CNs.  This heterogeneous organization enables context-dependent regulation of information flow, providing a foundation for adaptive computation.

The input signal is simultaneously received by a CN and its associated RN, shown in Fig.~\ref{fig:AN3_base_model}. The RN dynamically modulates the effective computational weight based on the input signal and its accumulated regulatory state. Inspired by molecular accumulation and degradation in bacterial GRNs, AN$^3$ incorporates a regulatory memory mechanism expressed as

\begin{equation}
R_{j,t} = \lambda_j R_{j,t-1} + (1-\lambda_j)i_{t},
\quad R_{j,0}=0
\label{eq:AN3_memory}
\end{equation}

where $j$ indexes the CN--RN pair and $t$ denotes the discrete computational time step. $R_{j,t}$ represents the regulatory memory state, $i_{t}$ is the current input signal, and $\lambda_j \in [0,1)$ is a learnable memory retention coefficient that determines the contribution of historical regulatory activity. The CN output is then computed as


\begin{equation}
O_{j,t+1} = i_{t}\left(w_{(CN,j)} + w_{(RN,j)}R_{j,t}\right) + \beta_j,
\label{eq:AN3_computation}
\end{equation}

where $O_{j,t+1}$ is the output of the $j$-th CN at time step $t+1$, $w_{(CN,j)}$ is the baseline computational weight, $w_{(RN,j)}$ determines the strength of regulatory influence, and $\beta_j$ is the learnable computational bias. The effective computational weight, $w_{(CN,j)} + w_{(RN,j)}R_{j,t}$, therefore varies with both current and historical input activity, enabling context-dependent modulation of information processing.

\subsection{Context-Aware Computing}

Context-aware computing in AN$^3$ arises from the dual role of incoming signals in computation and regulation. As described in Eq.~\ref{eq:AN3_computation}, an incoming signal influences both its direct computational contribution and its effective weight, introducing nonlinear input–output relationships. This mechanism allows the magnitude and sign of computational interactions to vary with the prevailing regulatory state without modifying the learned parameters. Unlike conventional ANNs that introduce nonlinearity primarily through activation functions, AN$^3$ embeds nonlinearity directly within computational interactions.


Beyond instantaneous input-dependent regulation, AN$^3$ incorporates persistent regulatory states that extend context sensitivity across successive computational steps. This temporal dimension enables historical activity to influence subsequent regulatory interactions, as discussed in the following subsection.

\subsection{Adaptive Temporal Memory Mechanisms}

The AN$^3$ incorporates temporal memory inspired by the accumulation and degradation of regulatory molecules in bacterial GRNs. As defined in Eq.~\ref{eq:AN3_memory}, each RN maintains a persistent internal state that integrates current input activity with information retained from preceding computational steps. This mechanism introduces temporal dependence without requiring explicit recurrent connections between CNs, allowing historical regulatory activity to influence subsequent computation within the existing CN–RN architecture.

The memory retention coefficient, $\lambda_j$, governs the temporal characteristics of each RN. When $\lambda_j=0$, the regulatory state depends exclusively on the current input, corresponding to instantaneous regulation. As $\lambda_j$ approaches unity, previously accumulated activity decays more slowly, extending the influence of historical inputs. Consequently, the regulatory state represents an exponentially weighted history of incoming signals, with older contributions diminishing geometrically over successive computational steps. This produces a fading-memory mechanism with a controllable retention timescale, rather than a fixed-length memory buffer. The resulting temporal persistence enables regulatory responses to exhibit delayed activation, gradual relaxation, and dependence on preceding input conditions.

A distinguishing feature of AN$^3$ is that memory retention is independently learnable for each node through evolutionary optimization. During training, the evolutionary learning jointly optimizes the baseline computational weights, regulatory coefficients, biases, and memory retention coefficients. Candidate solutions are evaluated over temporally ordered input sequences, with regulatory states updated sequentially and initialized to zero at the beginning of each evaluation. Through mutation and selection, different nodes can acquire distinct temporal integration characteristics according to the computational requirements of the training objective.

As presented in Eq.~\ref{eq:AN3_computation}, the retained regulatory state modulates the effective computational weight, allowing identical instantaneous inputs to generate different outputs depending on their preceding activity. Importantly, the optimized parameters remain fixed during inference, while the regulatory states continue to evolve with incoming signals. This provides a computational abstraction of molecular persistence in bacterial GRNs without explicitly modeling the underlying biochemical reaction kinetics.

\begin{figure*}[!t]
    \centering
    \includegraphics[width=1\linewidth]{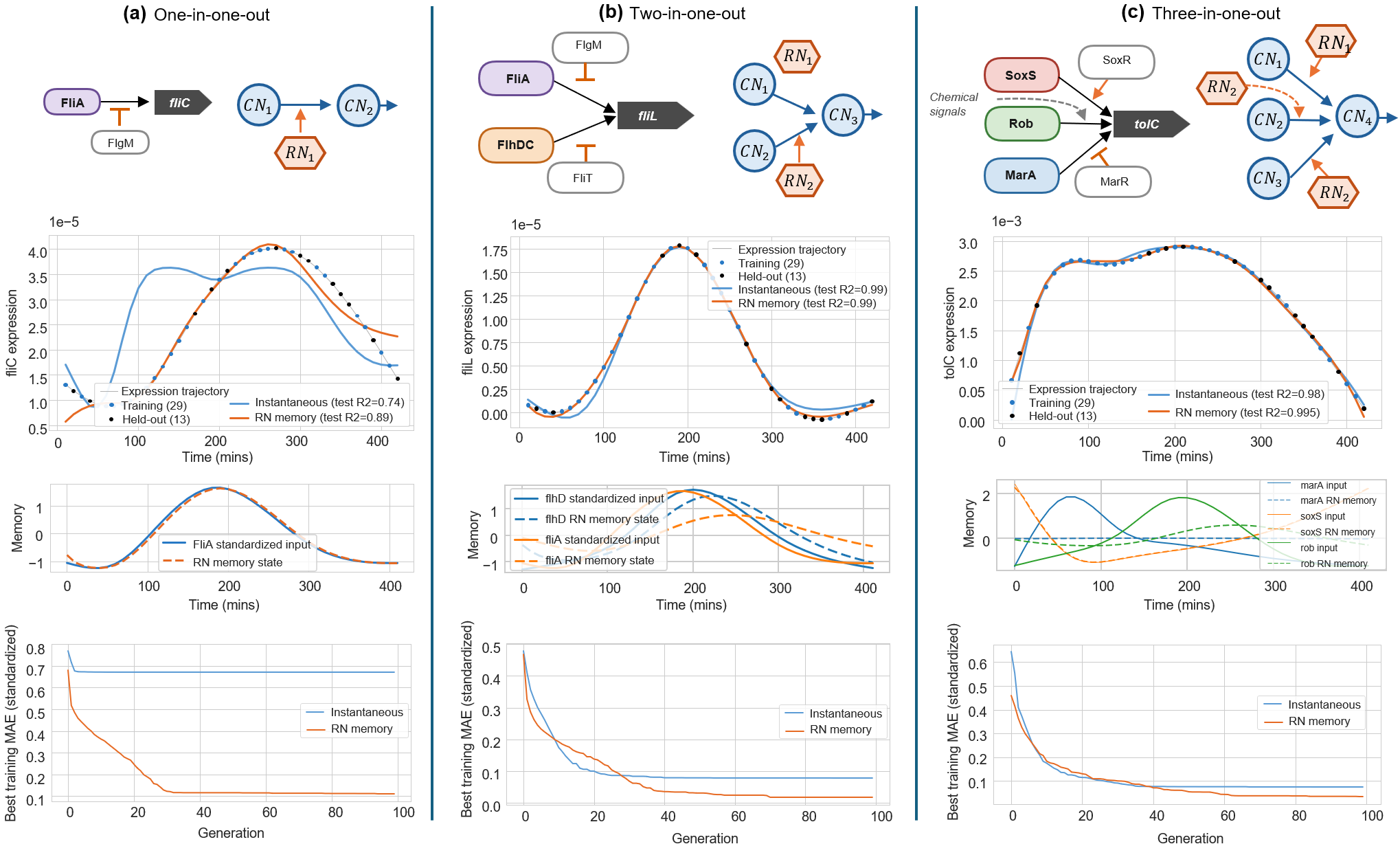}
     \caption{Biological inspiration and validation of AN$^3$ using \textit{E. coli} GRNs. Three GRN motifs of increasing complexity are examined: (a) FliA $\rightarrow$ \textit{fliC}, (b) FlhDC and FliA $\rightarrow$ \textit{fliL}, and (c) MarA, SoxS, and Rob $\rightarrow$ \textit{tolC}. From top to bottom, the panels illustrate the biological motifs and their corresponding AN$^3$ architectures, observed and predicted gene-expression dynamics, temporal evolution of regulatory memory states, and evolutionary learning convergence in terms of mean absolute error (MAE). Memory-enabled AN$^3$ achieves held-out $R^2$ values of 0.894, 0.999, and 0.995, respectively, while attaining lower training errors than instantaneous regulation across all three motifs. These results support the biological grounding and computational effectiveness of the proposed CN-RN architecture.}
    \label{fig:GRN_to_AN3}
\end{figure*}

\subsection{Population-Based Evolutionary Learning}

Each candidate solution encodes the baseline computational weights, regulatory weights, biases, and memory retention coefficients, represented by the parameter set $\Theta = \{w_{(CN,j)}, w_{(RN,j)}, \beta_j, \lambda_j\}_{j=1}^{N}$, where $N$ denotes the number of parameterized CN--RN pairs in the network. Unlike gradient-based optimization, the evolutionary approach evaluates candidate parameter configurations directly through their computational performance, without requiring derivatives of the regulatory dynamics.

Training proceeds through iterative population generation, fitness evaluation, selection, and mutation. At each generation, candidate parameter sets are evaluated by propagating chronologically ordered input sequences through the network, while updating regulatory memory states sequentially. Each evaluation begins with zero-initialized memory to ensure consistent comparisons between candidates. Fitness is determined by the prediction error, using either mean absolute error or root mean squared error over the designated training observations. The highest-performing candidates are retained as parents for the next generation, while offspring are generated through parameter-wise random perturbations. To balance localized parameter refinement and global exploration, mutations are selectively applied to a subset of inherited parameters, while additional candidates are randomly initialized to explore alternative regions of the parameter space. The best-performing solution is preserved across generations through elitism.

The optimization process supports distinct mutation rates for computational weights, regulatory coefficients, biases, and memory retention coefficients, allowing their evolutionary refinement to be controlled independently. Memory coefficients are constrained to $0\leq\lambda_j<1$ to maintain stable leaky-state retention. Through successive generations, the population progressively explores and refines combinations of computational and regulatory parameters, enabling the network to learn both input-dependent transformations and node-specific temporal dynamics. The resulting optimized parameters remain fixed during inference, while regulatory states continue to evolve in response to incoming signals.

\subsection{Biological Grounding of AN$^3$}

To establish the biological grounding of AN$^3$, we investigate whether its heterogeneous Computing Node–Regulatory Node (CN–RN) architecture can represent naturally occurring regulatory interactions and reproduce their associated gene-expression dynamics. The analysis integrates two complementary biological data sources: RegulonDB 11.0 \cite{tierrafria2022regulondb}, which provides experimentally characterized regulatory interactions in \textit{E. coli} K-12, and the NCBI Gene Expression Omnibus (GEO) dataset GSE65244 \cite{geo2017gse65244}, which provides temporal gene-expression measurements. RegulonDB is used to identify the biological regulatory structures, while the transcriptomic data provide the corresponding expression profiles for evaluating their computational representations.

Three representative GRN motifs of increasing complexity are examined. Fig.~\ref{fig:GRN_to_AN3}(a) illustrates FliA-mediated regulation of \textit{fliC}, with FlgM inhibiting FliA activity. Fig.~\ref{fig:GRN_to_AN3}(b) represents converging regulation of \textit{fliL} by FlhDC and FliA, whose activities are modulated by FliT and FlgM, respectively. Fig.~\ref{fig:GRN_to_AN3}(c) illustrates the regulation of a common downstream target, \textit{tolC}, by MarA, SoxS, and Rob. These motifs support the biological validity of the AN$^3$ abstraction by demonstrating that its computational and regulatory components reflect naturally occurring regulatory mechanisms in bacterial GRNs.

To assess this biological-to-computational correspondence, AN$^3$ models were trained to predict downstream gene-expression profiles from the corresponding upstream expression signals for each motif. We compared instantaneous regulation with the proposed regulatory-memory mechanism. For the one-input motif in Fig.~\ref{fig:GRN_to_AN3}(a), incorporating regulatory memory improves the held-out $R^2$ from approximately 0.74 to 0.894, more accurately reproducing the gradual increase, peak, and subsequent decline in gene expression. For the two-input motif in Fig.~\ref{fig:GRN_to_AN3}(b), both regulatory mechanisms closely reproduce the observed expression dynamics, with memory-enabled AN$^3$ achieving an $R^2$ of 0.999. Similarly, for the three-input motif in Fig.~\ref{fig:GRN_to_AN3}(c), regulatory memory improves the held-out $R^2$ from approximately 0.98 to 0.995, capturing the combined influence of multiple upstream regulatory signals.

The regulatory-memory trajectories further reveal distinct temporal integration characteristics across the three motifs. While the regulatory state closely follows the input activity in Fig.~\ref{fig:GRN_to_AN3}(a), the RNs in Fig.~\ref{fig:GRN_to_AN3}(b) and (c) exhibit different degrees of temporal persistence, attenuation, and delay relative to their corresponding inputs. These differences illustrate the ability of individual RNs to independently learn temporal integration characteristics according to their computational roles. Furthermore, the evolutionary learning trajectories show that memory-enabled AN$^3$ achieves lower training mean absolute errors (MAEs) across all three motifs. This improvement is particularly pronounced in Fig.~\ref{fig:GRN_to_AN3}(a), where the instantaneous model rapidly reaches an error plateau, while the memory-enabled model continues to improve over successive generations.

Importantly, AN$^3$ does not explicitly simulate the molecular kinetics of individual regulatory proteins. Instead, it abstracts the underlying principles of heterogeneous regulation, dynamic modulation, and temporal persistence into artificial computational mechanisms. The correspondence between biological regulatory structures, learned temporal characteristics, and predictive performance provides initial evidence that the proposed architecture is grounded in identifiable biological regulatory principles rather than an arbitrary computational analogy.

\section{DEMONSTRATING AN$^3$ COMPUTING CAPABILITIES}

To demonstrate the computational capabilities of AN$^3$, we evaluate its ability to approximate nonlinear functions, learn from limited training data, and generalize beyond observed inputs. We also compare its predictive performance and parameter requirements with conventional Feed-Forward Neural Networks (FFNNs). These experiments provide initial evidence of how the regulatory interactions and heterogeneous computational units of AN$^3$ can support expressive computation using compact network structures.

\begin{figure}[!t]
\centerline{\includegraphics[width=\linewidth]{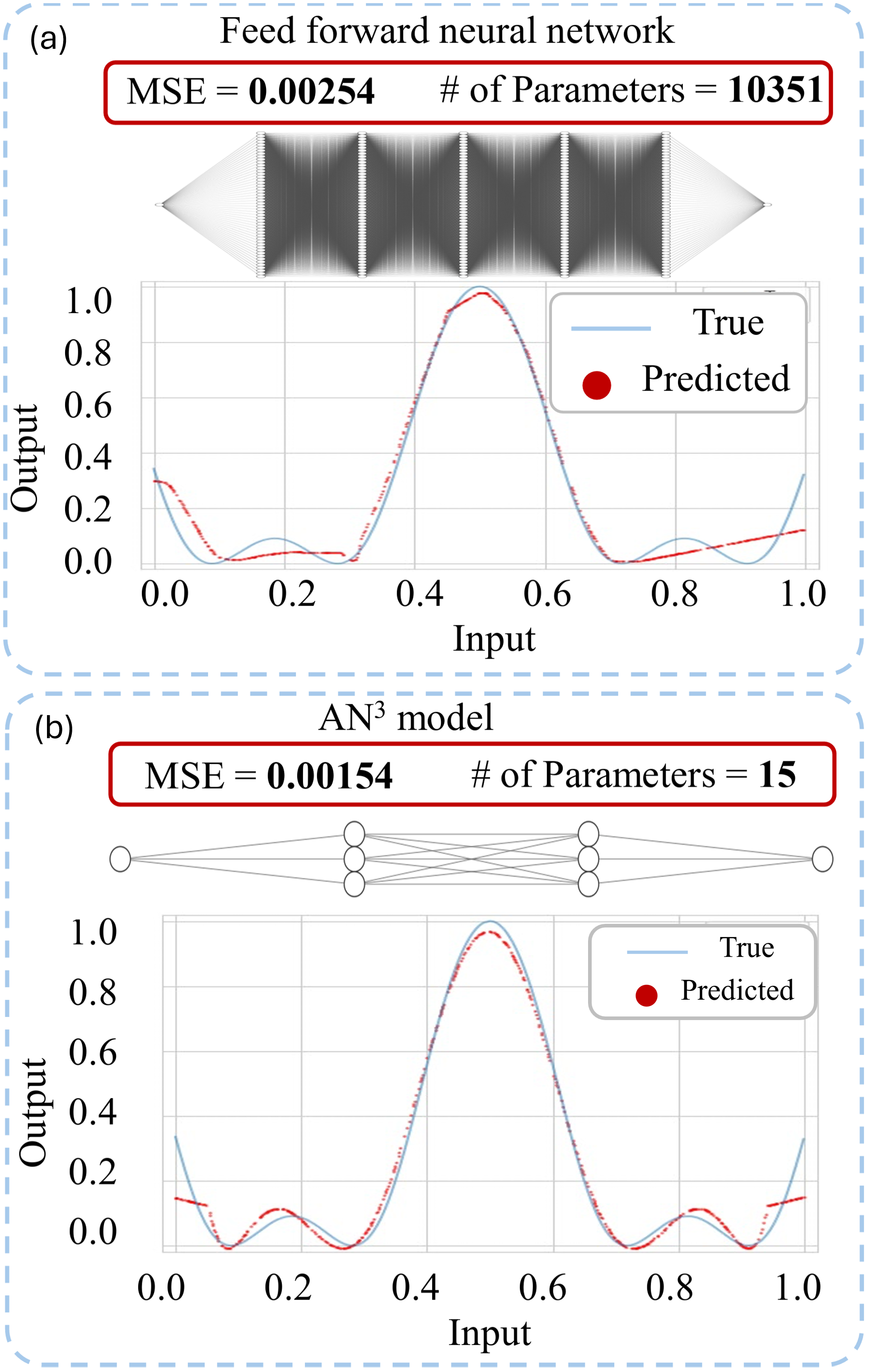}}
\caption{Comparison of pattern approximation using (a) FFNN, and (b) AN$^3$ network structure.}
\label{fig:ComRegression}
\end{figure}

\begin{figure*}[!t]
\centerline{\includegraphics[width=\textwidth]{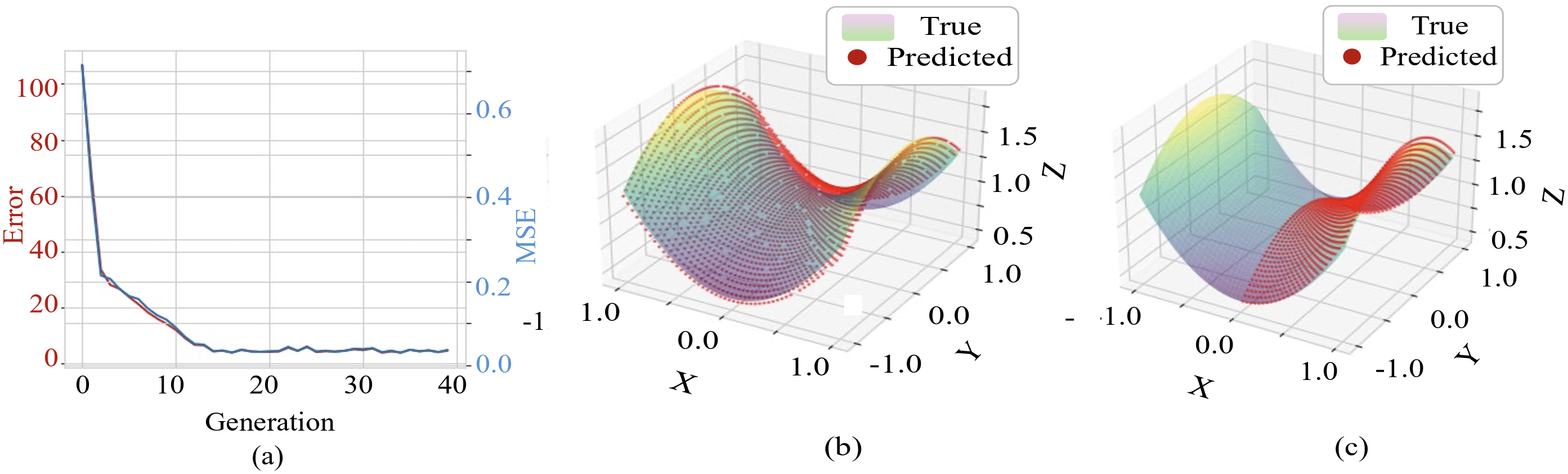}}
\caption{AN$^3$ model performance on the 2D function $f(x,y) = 0.5x^2 - 0.5y^2 + 1$, showing (a) training convergence with decreasing error, (b) predicted and true surfaces using randomly selected training points, and (c) generalization to an unseen region ($x > 0$). The missing points in the predicted surfaces correspond to training samples, which are excluded from the visualization to highlight predictive performance on unseen data.}

\label{fig:2Dfunction}
\end{figure*}

\subsection{Nonlinear Function Approximation}

We first evaluate the ability of AN$^3$ to approximate nonlinear functions using the regulatory interactions between CNs and RNs introduced in the Artificial Non-Neuronal Network Paradigm section. As shown in Fig.~\ref{fig:ComRegression}, we consider the composite trigonometric function $f(x)=\sin(-1+\cos(x))$, which combines nested nonlinear transformations, multiple local extrema, and varying curvature, providing a challenging benchmark for assessing the ability of AN$^3$ to capture complex, non-monotonic input–output relationships. The AN$^3$ model consists of only 15 trainable parameters, compared with 10,351 parameters in an FFNN. AN$^3$ achieves a lower mean squared error (MSE) of 0.00154, compared with 0.00254 for the FFNN. Its predicted output closely follows the target function, including regions where the FFNN exhibits noticeable deviations. These results demonstrate the potential of AN$^3$ to approximate nonlinear relationships using a compact network structure. In particular, the input-dependent regulatory modulation described in the Context-Aware Computing subsection introduces nonlinear interactions between CNs, contributing to the network's computational expressiveness.

\subsection{Learning and Generalization}

We next investigate the learning and generalization capabilities of AN$^3$ using a two-dimensional nonlinear function, $f(x,y)=0.5x^2-0.5y^2+1$, which produces a saddle-shaped surface. The AN$^3$ architecture consists of five CNs and four RNs, trained using only 20 data points. Employing the evolutionary learning mechanism introduced in the Population-Based Evolutionary Learning subsection, successive generations of candidate networks are optimized through selection and parameter modification. As shown in Fig.~\ref{fig:2Dfunction}(a), this process progressively reduces the approximation error, with substantial improvements occurring within the first ten generations before stabilizing near zero.

Figure~\ref{fig:2Dfunction}(b) shows that the trained AN$^3$ closely approximates the target surface despite the limited training samples, illustrating the nonlinear representation capabilities of its compact regulatory architecture. Furthermore, Fig.~\ref{fig:2Dfunction}(c) demonstrates that AN$^3$ can generalize to an unseen region ($x>0$), where its predictions continue to closely follow the target function. These results suggest that evolutionary optimization, combined with nonlinear CN–RN interactions, can produce compact models capable of learning from limited observations and extending predictions beyond the training domain.

\begin{figure}[!t]
\centering
\includegraphics[width=1\linewidth]{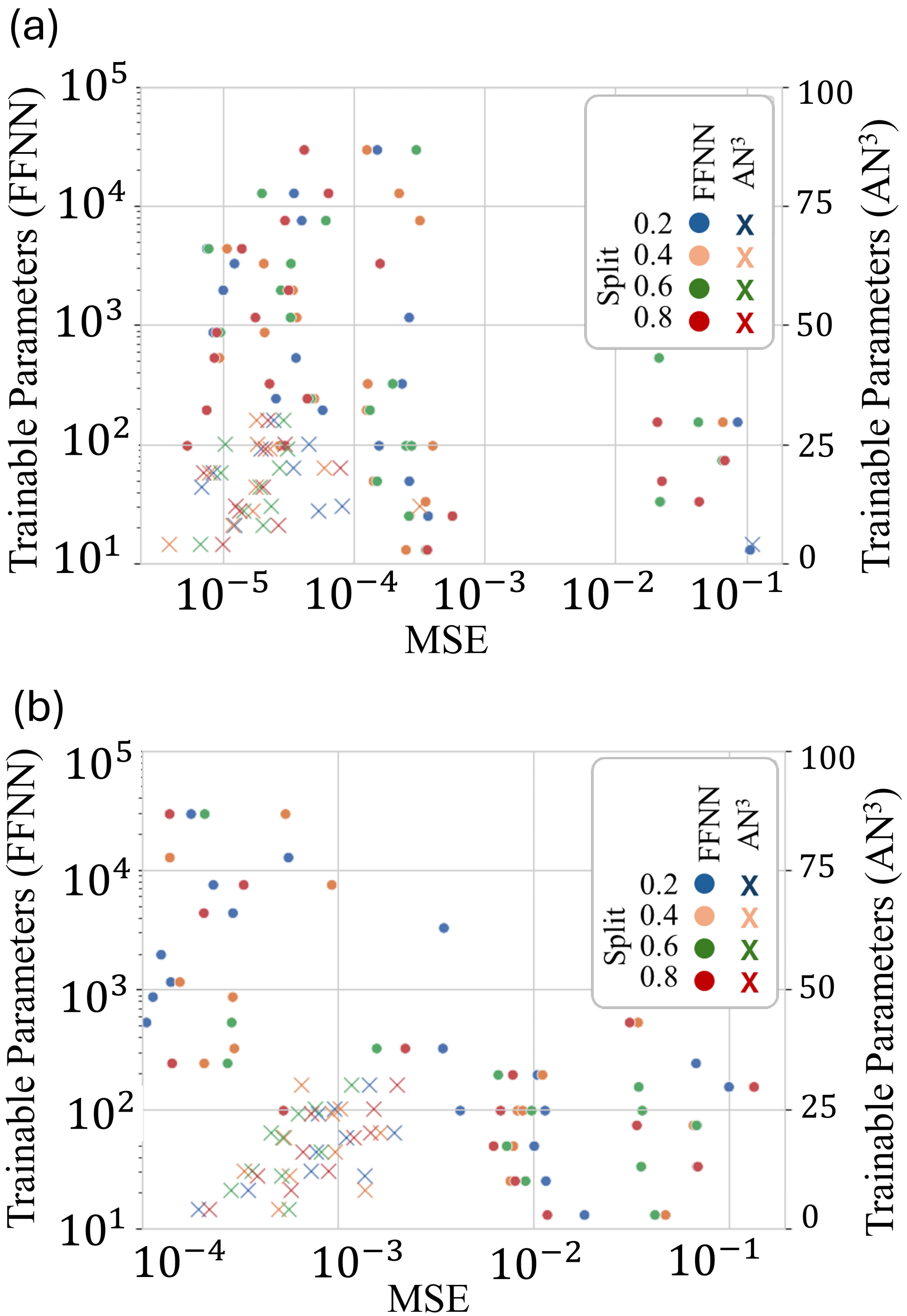}
\caption{Comparison of AN$^3$ and FFNN performance in approximating (a) $\sin(x)$ and (b) $e^{-x^2}\sin(5x)$ across different train-test splits. The results illustrate the relationship between mean squared error (MSE) and the number of trainable parameters, with circles representing FFNNs and crosses representing AN$^3$ models.}
\label{fig:AN3vFFNN}
\end{figure}
\subsection{Comparison with FFNN}

Finally, we compare the computational performance of AN$^3$ with FFNN using two nonlinear functions, which are $\sin(x)$ and $e^{-x^2}\sin(5x)$. Both models are evaluated under different train-test splits, ranging from 0.2 to 0.8, to investigate their performance under varying amounts of training data. As shown in Fig.~\ref{fig:AN3vFFNN}(a) and (b), AN$^3$ consistently achieves comparable or lower MSE, while requiring substantially fewer trainable parameters than FFNNs. This advantage is particularly evident when training data are limited, suggesting that AN$^3$ can capture nonlinear relationships efficiently without requiring large network structures.

These findings highlight the potential of AN$^3$ as an alternative computational architecture that achieves competitive predictive performance through compact regulatory networks. Rather than relying primarily on increasing the number of artificial neurons and weighted connections, AN$^3$ exploits heterogeneous CNs and RNs to achieve nonlinear expressivity with fewer trainable parameters. 

\section{OPEN RESEARCH OPPORTUNITIES}
AN$^3$ introduces opportunities to explore computational architectures inspired by non-neuronal biological intelligence. While the initial architecture draws on bacterial GRNs, several research directions remain open for establishing AN$^3$ as a broader computational paradigm.

\subsection{Discovering Computational Principles Beyond Neurons}
Bacterial regulatory networks exhibit diverse mechanisms for processing information, including regulatory feedback, molecular memory, and context-dependent interactions. Future research could investigate how additional biological mechanisms can be abstracted into new computational primitives, potentially revealing forms of information processing not commonly represented in conventional neural architectures.

\subsection{Learning and Plasticity in AN$^3$}
An important challenge is developing learning mechanisms that exploit the heterogeneous and adaptive nature of regulatory networks. Beyond evolutionary parameter optimization, future AN$^3$ systems could investigate dynamic restructuring of regulatory interactions, localized learning, and adaptation to changing environments without requiring complete retraining.

\subsection{Matching Biological Architectures to AI Problems}
Rather than seeking to replace conventional deep learning, AN$^3$ offers an opportunity to investigate whether particular computational problems benefit from architectures inspired by specific biological regulatory mechanisms. For example, problems involving changing environments, temporal dependencies, cooperation, competition, or adaptive decision-making may benefit from different regulatory structures. An important research question is how the organization of an artificial network can be matched to the characteristics of the problem it is designed to solve.

\subsection{From Bacteria to a Broader AN$^3$ Ecosystem}
Bacterial GRNs represent an initial biological model for AN$^3$, rather than its defining limitation. Future architectures could draw inspiration from other non-neuronal biological systems, including cellular signaling networks, metabolic networks, and collective microbial behavior. Exploring these systems could expand AN$^3$ into a broader family of artificial computational architectures based on diverse forms of biological information processing.

\section{CONCLUSION}
This paper introduced Artificial Non-Neuronal Networks (AN$^3$), a new direction in artificial intelligence inspired by the information-processing mechanisms of non-neuronal biological systems. Drawing on bacterial GRNs, AN$^3$ incorporates heterogeneous computing and regulatory nodes, temporal memory, and evolutionary learning to support adaptive computation. Initial experiments demonstrate its ability to approximate nonlinear functions and generalize to unseen inputs using compact network architectures. While further investigation is needed to establish its capabilities and limitations, AN$^3$ opens opportunities to explore alternative computational architectures beyond neuron-inspired models. More broadly, this work lays the foundation for a new family of AI systems inspired by the diverse information-processing mechanisms found in nature.

\section{ACKNOWLEDGMENTS}
This work was supported in part by the U.S. National Science Foundation (NSF) under Grant No. 2550889.

\def\refname{REFERENCES}

\bibliographystyle{IEEEtran}
\bibliography{ref}

\begin{IEEEbiographynophoto}{Samitha Somathilaka}is a postdoctoral research fellow at the School of Computing, University of Nebraska-Lincoln, Lincoln, NE, 68588-0150, USA. His research focuses on bacterial gene regulation-based bio-computing, wet-neuromorphic computing, and molecular communication. Somathilaka received his Ph.D. degree from South East Technological University. Contact him at ssomathilaka2@unl.edu. 
\end{IEEEbiographynophoto}

\begin{IEEEbiographynophoto}{Sasitharan Balasubramaniam} is an associate
professor at the School of Computing, University of Nebraska-Lincoln, Lincoln, NE, 68588, USA. His research interests include molecular computing and communications, Internet of Bio-Nano Things, as well as bio-inspired systems. Balasubramaniam received his Ph.D. degree in computer science from the University of Queensland, Australia.  Contact him at sasi@unl.edu.
\end{IEEEbiographynophoto}

\end{document}